\documentclass[runningheads]{llncs}
\usepackage[T1]{fontenc}
\usepackage{lmodern}
\usepackage{graphicx}
\usepackage{bm}
\usepackage{color}
\usepackage{tabularx}
\usepackage{booktabs}
\usepackage{longtable}
\usepackage{amsmath}
\usepackage{amssymb}
\usepackage{multirow}
\usepackage{multicol}
\usepackage[labelfont=bf, labelsep=period]{caption}
\usepackage[hidelinks,hyperfootnotes=false]{hyperref}

\hypersetup{
  pdftitle={CA-Seg: An attribute-based medical image segmentation framework for unified out-of-distribution medical image segmentation},
  pdfauthor={Yunxiang Liu, Johan Verjans, Vu Minh Hieu Phan, Zhibin Liao},
  pdfsubject={Medical Image Understanding and Analysis (MIUA 2025), with supplementary material},
  bookmarksnumbered=true,
  bookmarksopen=true,
  bookmarksopenlevel=1,
  bookmarksdepth=2,
  pdfdisplaydoctitle=true
}
\usepackage{etoolbox}
\AtBeginEnvironment{thebibliography}{}
\patchcmd{\abstract}{\leftmargin=1cm}{\leftmargin=0.28cm}{}{}
\begin{document}
\title{CA-Seg: An attribute-based medical image segmentation framework for unified out-of-distribution medical image segmentation}
\titlerunning{CA-Seg}
\author{Yunxiang Liu\inst{1,2}\orcidID{0009-0006-5224-3057} \and
Johan Verjans\inst{1,2}\orcidID{0000-0002-8336-6774} \and
Vu~Minh~Hieu~Phan\inst{1,2}\orcidID{0000-0003-3861-0296} \and
Zhibin~Liao\inst{1,2}\orcidID{0000-0001-9965-4511}\thanks{Corresponding author. Email: zhibin.liao@adelaide.edu.au}}
\authorrunning{Y. Liu et al.}

\institute{University of Adelaide, Adelaide, South Australia
5005 Australia \\
\url{https://www.adelaide.edu.au} \and
Australia Institute for Machine Learning, University of Adelaide, Adelaide, Australia\\
\email{\{yunxiang.liu,johan.verjans, vuminhhieu.phan, zhibin.liao\}@adelaide.edu.au}}

\maketitle
\begingroup
\renewcommand{\thefootnote}{}
\footnotetext{\raggedright
The peer-reviewed, accepted manuscript of the main paper excludes publisher edits and later corrections. \href{https://www.springernature.com/gp/open-science/policies/accepted-manuscript-terms}{\textit{Springer Nature's accepted manuscript terms apply.}}
For the version of record, see \textit{Medical Image Understanding and Analysis}
(MIUA 2025), LNCS 15918, pp.~17--31, Springer (2026).
\href{https://doi.org/10.1007/978-3-031-98694-9_2}{\textcolor{blue}{doi.org/10.1007/978-3-031-98694-9\_2}}.}
\endgroup              %
\vspace{-0.25cm}
\begin{abstract}
Accurate medical image segmentation is challenging due to the high variance of out-of-distribution (OOD) data, which is costly for acquisition and annotation. However, existing methods often focus on the sub-scenarios of the OOD problem (eg, Domain generalization) and approach this via a pretraining and fine-tuning domain adaptation paradigm, which does not explicitly utilize the intrinsic semantic relationship among those OOD tasks. To address this problem, we introduce a novel Attribute-Based Segmentation (CA-Seg) method to unify the OOD problems, where only the OOD object class semantic information is required to bridge the domain gap. CA-Seg contains two stages of learning: high-level semantic abstraction learning and low-level visual pattern learning.
In the first stage of the training phase, we extract morphological knowledge of the tissue/organ of interest using an off-the-shelf Vision-Language Model (VLM), leveraging its rich language and image pattern association ability to describe class semantics into a set of human-understandable text attributes. Subsequently, the concepts serve as a condition to guide the low-level visual pattern learning by using the flow-matching or dice loss. During the adaptation phase, CA-Seg only requires the OOD class labels to rebind the attributes and the target object class to achieve good segmentation performance. CA-Seg addresses the limitations of data scarcity in the broad OOD problems and is computationally efficient in adapting to the OOD data, making it ideal in resource-constrained settings. We evaluated CA-Seg on 3 common OOD tasks in medical image segmentation, demonstrating a high cross-domain segmentation performance with limited data availability. Our code is available at \url{https://github.com/iClaude1998/CA-seg}

\end{abstract}
\section{Introduction}

Existing medical image segmentation algorithms assume the examples in the training and test sets are independent and identically distributed (IID).
However, such a condition is hard to satisfy due to the high variety of medical images from different sites, sequences,
modalities, etc. \cite{yoon2023domain}. To address this, lots of domain generalization methods \cite{bi2023mi,gu2023cddsa} generalize the medical images from multiple source domains to the unseen target domain for solving this problem. However, due to the data-sacrificing issue, it is hard to access the data from multiple sources. Moreover, the problem those methods aim to solve is a single aspect of the OOD problem, and the problem
for which most methods tackle is relatively simple (multi-site, multi-sequence). Therefore, there is a lack of a framework to tackle multiple OOD problems simultaneously
while extending the current domain generalization problem to more OOD scenarios.

The core challenge is identifying a unified representation that is invariant to the image domain. Since the segmentation targets can be effectively characterized by low-level morphological attributes such as shape, texture, and spatial location, our goal is to equip the model with the capacity to generalize to OOD examples by explicitly incorporating morphological priors. Recent approaches \cite{liu2022single,zhang2024shan} have attempted to mitigate domain discrepancies by leveraging shape priors. Despite achieving promising performance, these approaches depend heavily on manually crafted knowledge, either through dictionary learning or explicit annotation of shape priors, thus limiting their general applicability in OOD segmentation scenarios.

Recent advancements in Vision Language Models (VLMs) have spurred efforts to enhance computer vision segmentation tasks by
leveraging the extensive semantic knowledge of large pre-trained models in areas such as
weakly supervised learning \cite{lin2024semples}, open-vocabulary segmentation \cite{yuan2024open}, and fine-tuning \cite{luddecke2022image} strategies.
Despite these advances, the application of pre-trained VLMs within the medical domain, particularly for medical image segmentation, remains under-explored.
Existing approaches~\cite{anand2023one,kirillov2023segment,poudel2023exploring,liu2023clip} leverage the image-text association ability from CLIP and
the off-the-shelf segmentation ability from the Segment Anything Model (SAM), However, these methods still struggle in addressing OOD medical segmentation tasks. The primary reason behind their suboptimal performance is that they fail to sufficiently leverage the potential capability of the VLMs to extract low-level morphological features through effective text-image interaction.

In this paper, we introduce a unified framework that uses the semantic knowledge from vision-language models (VLMs) to enable effective and generalizable out-of-distribution (OOD) medical image segmentation.
We start by leveraging a large language model to generate multiple textual descriptions of an organ’s low-level characteristics and compute the GradCAM
\cite{selvaraju2017grad} (a visualization of the relevant image regions associated with the texts), which we simply refer to as CAMs.
However, the initial CAMs are primitive and can highlight irrelevant image regions instead of the focused object.
To align those CAMs to the target segmentation class, we learn to recombine the CAMs to
a singular high-level concretization of the object class (a visualizable low-resolution segmentation prediction)
We call the Semantic Shape Prior (SSP), guided by either pixel-wise ground truth annotations or high-level text descriptions.
In the second stage of our framework, we refine the SSP into a fully depicted segmentation prediction by dice or flow-matching.
We test CA-Seg on three common OOD scenarios in medical image segmentation: (1) cross-domain generalization, where target modality images were not seen during training;
(2) cross-object segmentation in the same modality (e.g., segment an organ that was not labeled in the training images); and
(3) cross-view segmentation, which aims to generalize segmentation of the same organ in a new imaging view (e.g., segment the same heart chamber imaged in a different echo ultrasound view).

In summary, our methodology decouples the segmentation process into two interrelated phases, materializing CLIP’s semantic knowledge into
Tangible semantics in segmentation outcomes.
Our contributions are:
\begin{enumerate}
    \item We introduce a two-stage OOD semantic segmentation framework where the first stage enables high-level semantic concretization, leveraging the morphological tissue/organ knowledge from PMCCLIP \cite{lin2023pmc} to generate a coarse, low-resolution segmentation we call Semantic Shape Prior (SSP).
    \item In the second stage, we show that low-level visual pattern learning is the key to achieving generalizability in medical OOD problems and demonstrate how the flow-matching algorithm can be used to generate a meticulous depiction of the target object from the SSP.
    \item We identify three commonly encountered OOD scenarios in medical image analysis and establish benchmarks to validate CA-Seg in terms of generalization capability.
\end{enumerate}

\section{Related Work}

\subsection{Domain Generalization for Medical Image segmentation}

Domain generalization aims to enhance model performance on unseen target domains by training with multiple source domains \cite{wang2022generalizing,yoon2023domain,zhou2022domain}. This problem is often divided into multi-source and single-source domain generalization. The key distinction lies in the number of source domains: multi-source involves more than one, whereas single-source does not \cite{yoon2023domain}. Single-source domain generalization is more challenging, as it cannot learn inter-domain relationships due to having only one source. However, it offers higher research potential because it requires fewer datasets. Currently, single-source domain generalization methods are designed for specific, simpler scenarios like cross-site \cite{karani2021test,bi2023mi,wang2021embracing,wen2024denoising,wang2024leveraging,gao2024desam}, cross-sequence \cite{zhang2022motion,zhou2022generalizable,xu2022adversarial}, and cross-modality \cite{su2023rethinking,zhou2022generalizable,xu2022adversarial} tasks. There is, however, an opportunity to explore a unified framework capable of addressing multiple OOD scenarios, as customizing solutions for the diverse range of medical images can be cumbersome. Furthermore, there is potential to extend domain generalization to more complex OOD cases, such as when the target domain involves different organs or views, eliminating the need to train a model for each specific OOD example.

To unify and extend multiple OOD cases into a single domain generalization framework, it's essential to identify a representation that is easily shareable and extensible across domains. One such representation is shape. Currently, \cite{liu2022single} addresses the cross-site domain generalization problem by developing a sparse shape dictionary shared among different sites. However, their method struggles when the shapes of the source and target domains differ. On the other hand, \cite{zhang2024shan} tackles the cross-site domain generalization issue by learning shape priors through the optimization of aspect ratio, size, and location derived from manually designed templates. Despite achieving promising results, their approach requires handcrafted templates from experienced experts, thus increasing the method's cost. Additionally, since both methods focus on simpler problems, their effectiveness in more challenging OOD scenarios remains uncertain.

\subsection{Leveraging the VLM for Medical Image Segmentation}

The application of pre-trained VLMs within the medical domain, particularly for medical image segmentation, remains under-explored \cite{lin2023pmc}.
Notably, Anand et al. \cite{anand2023one} employed CLIP for one-shot medical image segmentation by aligning similar pixels from the output feature maps of CLIP between query and reference image-label pairs, subsequently using these as prompts for SAM \cite{kirillov2023segment}.
Similarly, \cite{koleilat2024medclipsamv2} proposed MedCLIP-SAMv2, where they finetuned the BioMedCLIP\cite{zhang2023biomedclip} to prompt SAM for segmentation on three public datasets.
Although this approach demonstrated promising segmentation performance, our experiment indicates that its reliance on SAM revealed limitations when confronting out-of-distribution (OOD) scenarios that were absent from SAM’s pre-training data.
Furthermore, Poudel et al. \cite{poudel2023exploring} adopted a CLIPSeg-like \cite{luddecke2022image} structure to fine-tune BioMedCLIP \cite{zhang2023biomedclip}, training a text prompt decoder aligned with the CLIP image encoder across eleven 2D image datasets.
This method demonstrates the transferability of the image encoder, exhibiting overfitting to known domains and underperforming on unseen data.
Similarly, Liu et al. \cite{liu2023clip} leverages semantic concepts derived from CLIP's text branch for universal organ segmentation, partially addressing annotation challenges through CLIP’s word embedding, but they encountered difficulties generalizing to unknown domains owing to its fully supervised learning paradigm from image to mask.

\section{Method}

\begin{figure}[!htbp]
\centering
\includegraphics[width=0.8\textwidth]{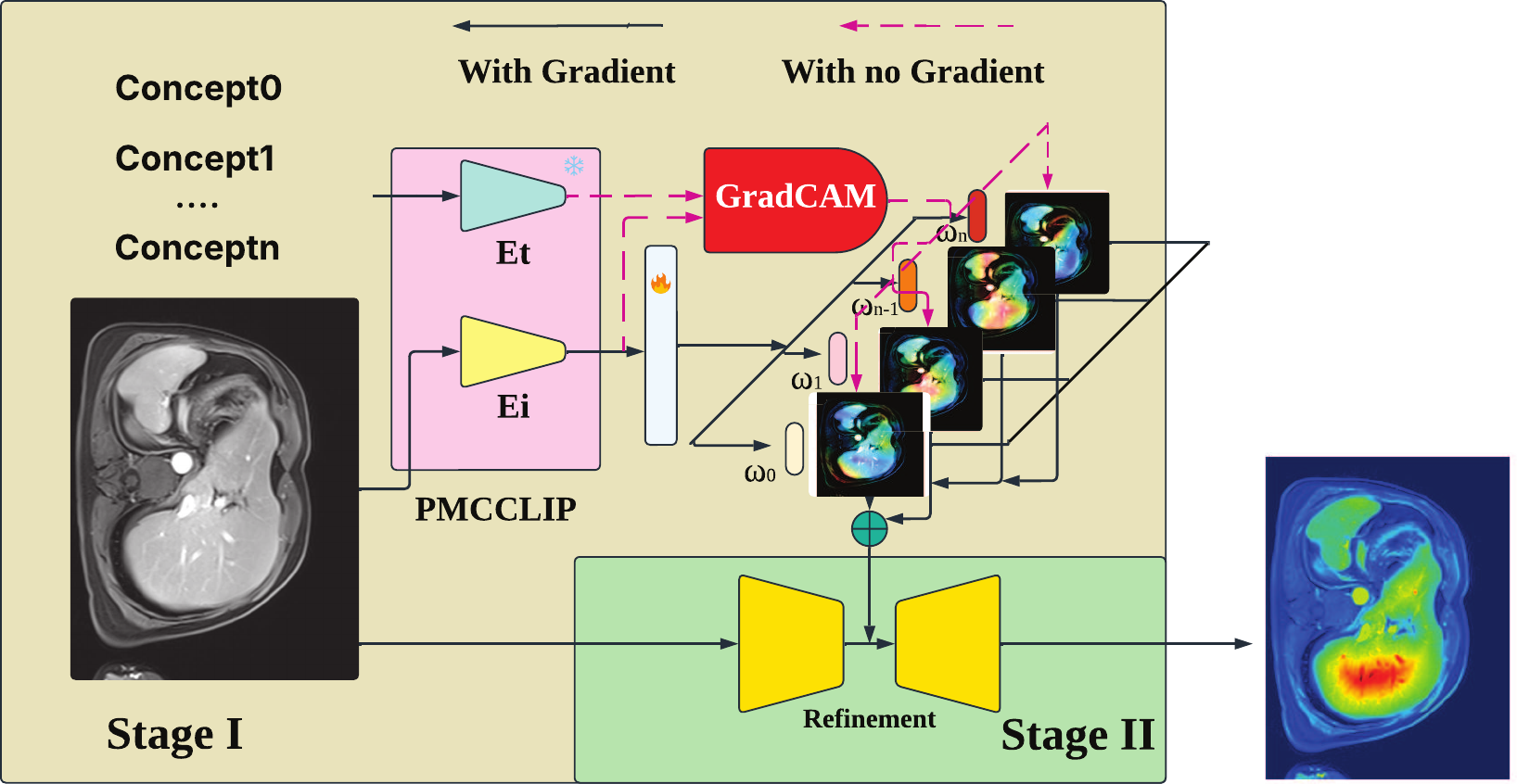}
\caption{Overview of the CA-Seg pipeline: Stage I utilizes a multimodal framework integrating PMCCLIP encoders to
create attention-based features via GradCAM~\cite{selvaraju2017grad}, combined with attribute scores (\(\omega\))
derived from the attribute matrix (\(\mathcal{W_a}\)) and image features. These features are then adjusted with morphological priors. In Stage II,
a flow-matching model refines these priors using noise perturbation (\(\epsilon \sim \mathcal{N}(0, 1)\)) and
 concatenated contextual information (CAT) to generate high-fidelity medical images.}
\label{fig1}
\end{figure}

An overall of the CA-Seg pipeline is shown in Fig.~\ref{fig1}, consisting of two stages: (I) the morphological knowledge concretization, and (II) the full resolution segmentation dictation stage realized by using the Flow-matching algorithm.

\begin{longtable}{@{}>{\raggedright\arraybackslash}p{\dimexpr.5\linewidth-\tabcolsep\relax}>{\raggedright\arraybackslash}p{\dimexpr.5\linewidth-\tabcolsep\relax}@{}}
\caption{The prompt-instruction pair used in GPT-4o to generate morphological descriptions of healthy organs from radiography images is shown. The system message guides the model’s behavior, while the user message defines the desired output structure.} \label{tab:0} \\[1ex]
\toprule
\textbf{System Message} & \textbf{User Message} \\
\midrule
\endfirsthead

\toprule
\textbf{System Message} & \textbf{User Message} \\
\midrule
\endhead

You are a radiologist capable of identifying and describing the morphological characteristics of \{organ\} through \{any modality\} images.
&
Make 128 sentences for describing the morphological characteristics of healthy \{organs\} in axial-view abdominal images. Please follow these instructions while generating the sentences:

1. Each sentence should contain 8-10 words.

2. Present the list in numeric order with dots.

3. Do not include the organ class name in the sentence.

4. Describe from the aspects of size, shape, location, margin, signal characteristics, homogeneity, structural integrity, etc.\\

\bottomrule
\end{longtable}

\subsection{Generating the Prompts of Morphological Characteristics of the target organ}

As Table \ref{tab:0} shows, we leverage GPT-4o to generate 128 short sentences to describe the morphological features of the target organ/tissue on specific domains, leveraging prompt engineering techniques.
Specifically, we utilize the system message feature in the OpenAI API to indicate the organ and domain background information.
For the user message, we first define several words of generated sentences (8-10 in our case) and the specific categories of morphological characteristics of the organ of interest, e.g., size, shape, location, margin, signal characteristics, homogeneity, and structural integrity.
Meanwhile, we give an in-context example from \cite{chowdhury2024adacbm} for generating a robust result. As a consequence, we are able to get the responses from GPT-4o, which is well organized for later GradCAM generalization. Here, we provide the answer in the cross-modality task as an example in the \hyperref[sup:start]{supplementary material}.

\begin{figure}[!htbp]
\centering
\includegraphics[width=0.8\textwidth]{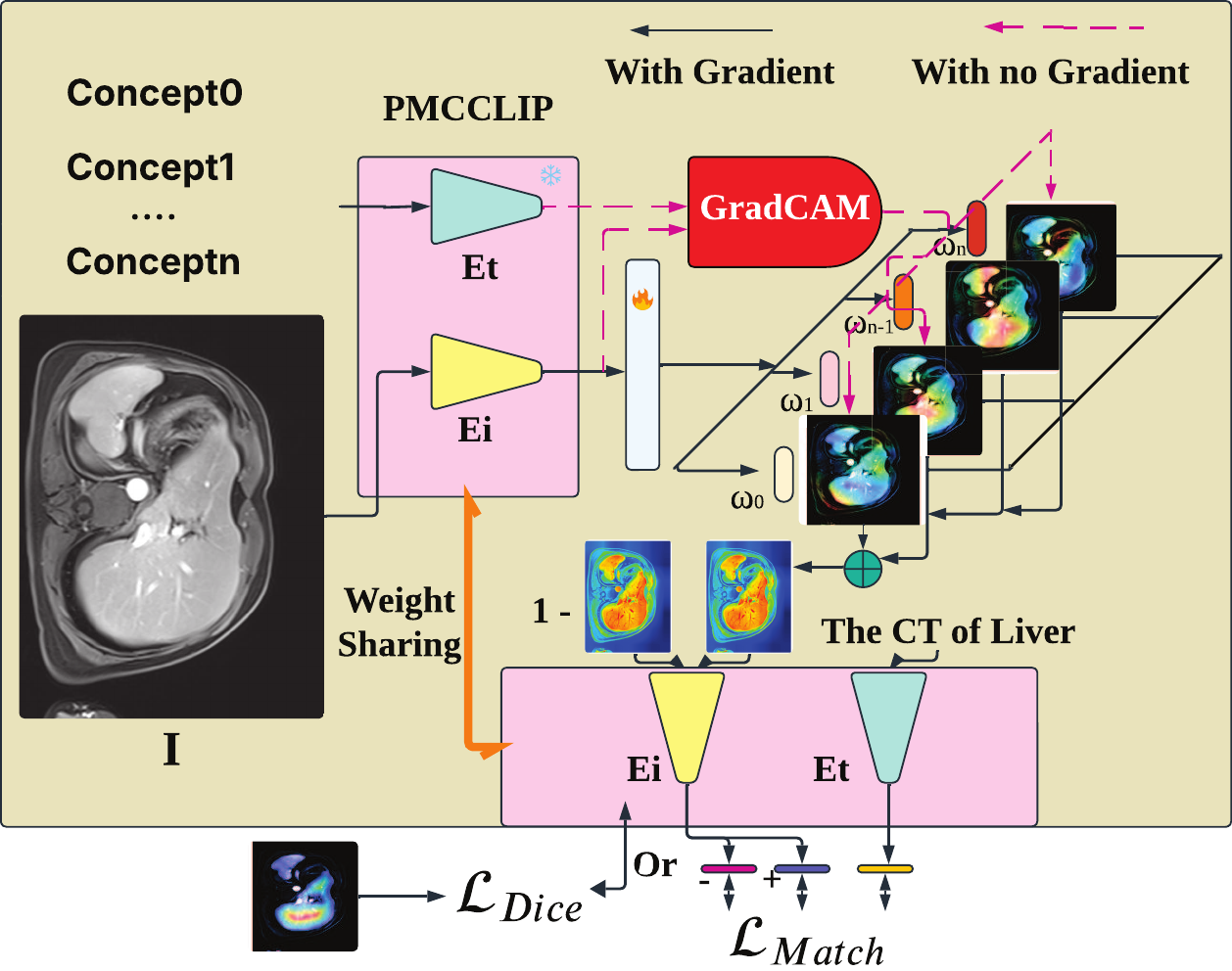}
\caption{The morphological knowledge concretization process in the stage-I training, we finetune the PMCCLIP by a linear layer to learn how to combine the GradCAMs into the SSP. Here, we provide two learning objectives in the fully supervised/weakly supervised scenarios. In the fully supervised case, the combined GradCAM $\mathbf{L}_n$ is optimized by the Dice Loss with the ground truth masks. In the weakly supervised scenario, we get the background count part of SSP by subtracting 1 from it 1, then we pass two maps through the image encoder of the PMCCLIP to get foreground and background features. Simultaneously, we extract the generalized text representation and compute the match loss among them. Here, $+$ and $-$ means $\mathbf{f}_{fg}$ and $\mathbf{f}_{bg}$}
\label{fig2}
\end{figure}

\subsection{Stage I: Morphological Knowledge Concretization}

As Fig. \ref{fig2} shows, let $\mathbf{I} \in \mathbb{R}^{H \times W}$ be an image depicting an organ (or tissue) of interest and $\mathcal{C} = \{c_n\}^{N}_{n=1}$ a set of $N$ text sentences describing morphological characters such as size, shape, and location of the organ, and $c$ represents a single description.
Following the terminologies of Concept Bottleneck Models~\cite{koh2020concept,oikarinen2023label,chowdhury2024adacbm}, we call the text descriptions concepts.
CA-Seg first computes their respective features $\mathbf{f}_\mathbf{I} \in \mathbb{R}^M$, $\mathbf{f}_c \in \mathbb{R}^M$, and $\mathbf{F}_{\mathcal{C}} = [\mathbf{f}_{c_1}, \ldots, \mathbf{f}_{c_n}] \in \mathbb{R}^{M \times N}$ by feeding through PMC-CLIP \cite{lin2023pmc}. Then we compute a softmax score $\mathbf{s} = \text{softmax}(\mathbf{F}_{\mathcal{C}}^{\top} \mathbf{f}_{\mathbf{I}})  \in \mathbb{R}^N$ of the image for all text descriptions, treating it temporarily as a concept classification model for computing GradCAM~\cite{selvaraju2017grad}.
Next, we compute the GradCAM heatmaps $\mathbf{L}_n \in R^{h \times w}$ of the image for every concept $c$ at the last convolutional layer of PMC-CLI's vision encoder, which has a spatial size of $h \times w$.
Using the score of the $n$-th sentence $\mathbf{s}_n$, and the $k$-th feature map of the last convolution layer $\mathbf{A}_k \in \mathbb{R}^{h \times w}$, we compute $\mathbf{L}_n$ as a weighted linear combination of the convolution feature maps:

\begin{equation}
\alpha_{k}^{n} = \frac{1}{h \times w} \sum_{i, j} \frac{\partial \mathbf{s}_n}{\partial \mathbf{A}_k^{(i,j)}}, \text{ and } \mathbf{L}_n = \sum_k \alpha_{k}^{n} A_k,
\label{eq:gradcam}
\end{equation}
where $i, j$ represent the spatial indices.
In simple words, GradCAM serves as a concretization procedure that visually describes various textural attributes of the target object.

After obtaining the GradCAM, we change the last linear projection layer at the end of BioMedCLIP's vision encoder to learn a new concept weight matrix $\mathbf{W} \in \mathbb{R}^{M \times N}$ to compute the concept score $\omega = \mathbf{W}^\top \mathbf{f}_\mathbf{I}\in \mathbb{R}^{N}$ of input image features $\mathbf{f}_\mathbf{I} \in \mathbb{R}^M$ computed by the frozen vision encoder of BioMedCLIP.
The learning of the concept weight matrix is divided into two scenarios.

\textbf{(1) Same organ different domains.} In the cross-modality and cross-view task where the two domains both contain the same organ, we assume the organ's segmentation mask is available from the source domain and $\mathbf{G} \in \mathbb{R}^{h \times w}$ is a \textit{down-sampled} ground truth segmentation mask.
Let us note the prediction of stage 1 as $\mathbf{P} = \sum_n\omega_n^\top \mathbf{L}_n \in \mathbb{R}^{h \times w}$, we choose Dice coefficient loss as the learning objective to combine the GradCAM to concretize of the morphology of the organ class:

\begin{equation}
\mathcal{L}_{\text{Dice}} = 1 - \frac{2 \sum_{i, j} \mathbf{P}_{(i, j)} \mathbf{G}_{(i, j)}}{\sum_{i, j} \mathbf{P}_{(i, j)} + \sum_{i, j} \mathbf{G}_{(i, j)}}.\label{equ:2}
\end{equation}

\textbf{(2) Unseen organ in the same domain.} In an unseen organ segmentation task where there is a lack of target organ annotations, inspired by \cite{lin2024semples}, we adopt a weakly supervised learning process that aims to teach $\mathbf{W}$ how to merge the low-level GradCAMs so that the SSP would align with a highly abstracted description of the organ $c' \notin \mathcal{C}$, e.g., ``liver in MRI image'', and its featurized counterpart $\mathbf{f}^\prime$. First, we compute a foreground-focused image feature $\mathbf{f}_{\text{fg}}$ and its background counterpart $\mathbf{f}_{\text{bg}}$ by:

\begin{align}
\mathbf{f}_{\text{fg}} = \text{Ei}(\mathbf{I} \cdot \sigma(\mathbf{P})), \text{ and, }
\mathbf{f}_{\text{bg}} = \text{Ei}(\mathbf{I} \cdot \sigma(1-\mathbf{P})),
\end{align}
where $\sigma(. )$ denotes the sigmoid function that normalizes the pixels of $\mathbf{P}$ between 0 and 1, $\text{Ei}(. )$ is the image encoder of the PMCCLIP, creating a mask to highlight foreground/background regions in the image.
We then set the learning objective to make $\mathbf{f}_{\text{fg}}$ closer to the $\mathbf{f}^\prime$ while push $\mathbf{f}_{\text{bg}}$ away from $\mathbf{f}^\prime$:

\begin{equation}
\mathcal{L}_{\text{Match}} = \mathbb{E}(-\log(\text{cos}(\mathbf{f}_{\text{fg}}, \mathbf{f}^\prime))) + \lambda_\text{bg} \mathbb{E}(-\log(1-\text{cos}(\mathbf{f}_{\text{bg}}, \mathbf{f}^\prime))),
\end{equation}
Where $\text{cos}(\cdot)$ denotes the cosine similarity, and $\lambda_{\text{bg}}$ is a scalar hyperparameter that balances the focus between foreground/background loss components.

\subsection{Stage II: Segmentation Depiction by Visual Pattern Learning}

By learning the concept weight matrix, we generate the SSP prediction $\mathbf{P}$, which represents a coarse,
low-resolution segmentation of the target organ, inevitably lacking high-frequency details to generalize to a full-resolution segmentation
prediction. To learn detailed target organ boundary information, we train a network that has a similar structure to \cite{wu2024medsegdiff}, and use
$\mathbf{P}$ as a condition to guide the network learning the high-resolution predictions. Here, we use two learning objectives for visual pattern learning.

\noindent \textbf{RecFlow.} To get the target of Recflow, we convert the binary mask $\mathbf{G}$ into its unsigned distance transform representation $\mathbf{U}$ by:

\begin{equation}
\mathbf{U}_{(i, j)} =
\begin{cases}
\min\limits_{(m, n) \in \partial \mathbf{G}} \|(i, j) - (m, n) \|_2, & \text{if } \mathbf{G}_{(i, j)} = 1 \\
0, & \text{if } \mathbf{G}_{(i, j)} = 0.
\end{cases}
\end{equation}

Then, we utilize the flow matching algorithm which learns geometry mapping $\Psi: \epsilon \rightarrow \mathbf{U} \in \mathbb{R}^{H \times W}$,
expressed as  $\frac{d \Psi}{dt} = v_{\theta}(t)$ from an initial Gaussian noise image $\epsilon$, taking a series of steps $t$ to generate the full resolution
segmentation mask $\mathbf{U}$, conditioned on the shape prior $\mathbf{P}$ from Stage I. Here, $v_{\theta}(\cdot)$ denotes a
neural network architecture with model parameters $\theta$. Then, the learning objective is defined as:
\begin{align}
    \mathcal{L}_v = \left\| (\mathbf{U} - \epsilon) - v_{\theta}(\mathbf{U}_t, \mathbf{I}, \mathbf{P}, t) \right\|^2,
\label{6}
\end{align}
where $\mathbf{U}_t = t \cdot \epsilon + (1 - t) \cdot \mathbf{U}$ denotes the learning target at the $t$-th time step.
Finally, the variable $t$ represents timestamps sampled from a uniform distribution $t \sim U(0, 1000)$.
During the inference time, inspired by \cite{zhu2024flowie}, we apply mean value sampling to accelerate the inference process when
computing the final prediction from the Gaussian noise. Specifically, with the time interval set as $\Delta t > 1$, we sample $T$ time stamps
$\{0 \cdot \Delta t, \cdots, T \cdot \Delta t \}$. The flow displacement can be computed as:

\begin{equation}
    \tilde{\mathbf{U}}_{t \Delta t} = \tilde{\mathbf{U}}_{(t-1) \Delta t} + \frac{1}{T} v_{\theta}(\tilde{\mathbf{U}}_{(t-1) \Delta t}, \mathbf{I}, \mathbf{P}, (t-1) \Delta t),
\end{equation}
where $\tilde{\mathbf{U}}$ denotes the full resolution segmentation prediction. In practice, we set $T=4$ and $\Delta t=250$.

\noindent \textbf{Dice.} We keep the model structure and train it
by dice loss, which follows a similar expression as  \ref{equ:2} but replace the $\mathbf{P}_{(i, j)}$ to $\tilde{\mathbf{P}}_{(i, j)}$ which is expressed as :

\begin{equation}
    \tilde{\mathbf{P}}_{(i, j)} = v_{\theta}(\mathbf{I}, {\mathbf{P}})_{(i, j)}
\end{equation}

\section{Experiments}

\textbf{Datasets.} We evaluate our pipeline on four public datasets to evaluate the generalization ability of our method in terms of three OOD settings. (1) Cross-Organ setting: We use the healthy lung segmentation task of the COVID-19 Radiography dataset \cite{chowdhury2020can,rahman2021exploring} as our in-domain training dataset. COVID-19 contains 10192 chest X-rays with the pixel-wise annotation of left and right lungs. For the out-of-domain dataset, we choose COVID-Seg \cite{yang2020covid}, which is a chest CT dataset that comprises 118 CT volumes. (2) Cross-organ: the MRI segmentation task of AMOS 2022 Multi-Modality Abdominal Multi-Organ Segmentation Challenge Dataset \cite{ji2022amos}, which contains 100 MRI volumes annotating 15 different organs. (3) Cross-view: CAMUS Cardiac Acquisitions for Multi-structure Ultrasound Segmentation dataset \cite{leclerc2019deep}, which contains the pixel-wise annotations of heart structure from two-chamber view. In the paper, we segment the left heart ventricle and the left heart atrium.

\noindent\textbf{Compared Methods.} Our proposed method is compared with the following approaches: (1) Baseline (DL), which trains a model of the same architecture using Dice loss. (2) MedSegDiffv2 \cite{wu2024medsegdiff}, a diffusion model designed for medical image segmentation, utilizing DDPM \cite{ho2020denoising}. (3) MedCLIP-SAMv2 \cite{koleilat2024medclipsamv2}, which employs BioMedCLIP and SAM for the task of medical image segmentation. (4) The approach from \cite{poudel2023exploring} involves training a text prompt decoder atop the BioMedCLIP image encoder for medical image segmentation. Additionally, we incorporate two more methods for a comprehensive evaluation: (5) PASS \cite{10812757}, learning the transformation of human-annotated shape priors for test-time adaptation, and (6) Medical SAM Adapter \cite{wu2023medical}, which finetunes SAM specifically for medical imaging tasks. These evaluations collectively demonstrate the superior performance of our proposed pipeline.

\noindent\textbf{Compared Metrics.} we utilize the dice score to evaluate the accuracy of our method compared to other baselines, which is shown as:

\begin{equation}
\text{Dice}(\tilde{\mathbf{P}}, \mathbf{G}) = \frac{2 \sum_{i, j} \tilde{\mathbf{P}}_{(i, j)} \mathbf{G}_{(i, j)} + \epsilon}{\sum_{i, j} \tilde{\mathbf{P}}_{(i, j)} + \sum_{i, j} \mathbf{G}_{(i, j)} + \epsilon}.
\end{equation}
For evaluating the model's performance on in-domain and out-of-domain datasets. we train our method along with baselines on the source domain datasets and test the in-domain dice score expressed as $\mathbf{Dice}_{in}$, then, we test the out-of-domain dice score ($\mathbf{Dice}_{out}$) of all the methods on target domain examples.

\noindent \textbf{Data Preprocessing.} We follows \cite{zhao2024biomedparse} to pre-process the dataset. (1) For the Cross-Modality task, we use images from the COVID-19 dataset as a training set. During test time, we utilize the COVID-19 and COVID-CT test datasets for in-domain and outside-domain testing. (2) For the cross-organ task, we calculate the average position of the organs in the training set and crop them accordingly. During training, we split the "liver" as the OOD data to test the transferability of our method. (3) For the Cross-View task, we train the model purely on 2CH or 4CH views and swap them during testing for evaluating the model's performance on out-of-distribution data.

\noindent\textbf{Implementation Details.} We train our stage I model on an RTX 4090 with a batch size set to 80. We employ Adam optimizer with warming up from 5e-4 to 1e-4, followed by an exponential learning rate decay with $\gamma$ equal to 0.98, and train 100 epochs.
For the stage II model, we train our model on images of resolution $224 \times 224$, batch size equal to 16 on 2 NVIDIA A100 40G GPUs with a batch size equal to 16, using the Adam optimizer. For the RecFlow objective, we keep the learning rate equal to $1 \times e^{-4}$, and train for 10,000 iterations. For Dice loss, we follow the same learning rate setting and train for 100 epochs until convergence.

\setcounter{table}{1}

\begin{table}
    \caption{The Comparison results of CA-seg across three different tasks. CA-Seg Recflow and CA-Seg Dice indicates different refinement stragies by flow-matching and Dice loss $\text{Dice}_\text{in}$ and $\text{Dice}_\text{out}$ present the segmentation results on In-domain and Out-domain data, $\text{Dice}_\text{mean}$ indicates the average of both.}
    \centering
    \resizebox{0.85\textwidth}{!}{
    \begin{tabular}{|l|l|c|c|}
        \hline
        \textbf{Methods} & \textbf{Tasks} & $\mathbf{Dice_{in} (\%)} \uparrow$ & $\mathbf{Dice_{out} (\%)} \uparrow$ \\
        \hline
        MedSegDIffv2 \cite{wu2024medsegdiff} &  \multirow{7}{*}{Cross-Modality (X-ray $\Rightarrow$ CT)}  & 64.21 & 56.09\\
        MedCLIP-SAMv2 \cite{koleilat2024medclipsamv2} & & 25.00 & 16.58\\
        MedVLSM \cite{poudel2023exploring} & & 95.87 & \underline{84.71}\\
        CLIP-Driven-Universal \cite{liu2023clip} & & \textbf{99.10} & 44.86\\
        PASS \cite{10812757} & & \underline{98.56} & 78.15\\
        \textbf{CA-Seg Recflow (Ours)} & & 93.01 & {82.40}\\
        \textbf{CA-Seg Dice (Ours)} & & 97.17 & \textbf{86.44}\\
        \hline
        MedCLIP-SAMv2 \cite{koleilat2024medclipsamv2} & \multirow{5}{*}{Cross-Organ (Liver excluded)} & 27.56 & {24.82}\\
        MedVLSM \cite{poudel2023exploring} & & 67.25 & 2.46\\
        Medical SAM Adapter \cite{wu2023medical} & & \underline{74.53} & 6.49\\
        \textbf{CA-Seg Recflow (Ours)} & & 68.01 & \textbf{32.32}\\
        \textbf{CA-Seg Dice (Ours)} & & \textbf{88.78} & \underline{30.37}\\
        \hline
        MedSegDIffv2 \cite{wu2024medsegdiff} &  \multirow{6}{*}{Cross-View (2CH $\Leftrightarrow$ 4CH)}  & 56.21 & 47.46\\
         CLIP-Driven-Universal \cite{liu2023clip} & & 90.72 & {85.35}\\
        MedVLSM \cite{poudel2023exploring} & & 88.73 & 77.58\\
        MedCLIP-SAMv2 \cite{koleilat2024medclipsamv2} & & 25.10 & 25.07 \\
        \textbf{CA-Seg Recflow (Ours)} & & \underline{91.55} & \textbf{91.14}\\
        \textbf{CA-Seg Dice (Ours)} & & \textbf{95.45} & \underline{88.92}\\
        \hline
    \end{tabular}
    }
    \label{tab1}
\end{table}

\subsection{Experiment Results}

\noindent\textbf{Comparison for Accuracy.} The experimental results are presented in Table \ref{tab1}. We observed the following:

\begin{enumerate}
  \item \noindent\textbf{In-Domain Segmentation Performance.} CA-Seg demonstrates superior in-domain segmentation performance across both cross-organ and cross-view tasks when trained using Dice loss. This suggests that SSP effectively enhances in-domain performance.
  \item \noindent\textbf{OOD Performance.} Notably, our method achieves the highest Dice score compared to other approaches for OOD data. In particular, the refinement method using Dice loss exhibits the best cross-modality performance and ranks second-best for cross-organ and cross-view tasks. This indicates that Dice loss effectively learns domain-invariant features, especially when domain discrepancies arise from intensity differences.
  \item \noindent\textbf{Refinement Strategy with Recflow.} The Recflow-based refinement strategy achieves optimal performance on cross-organ and cross-view tasks. This outcome is expected because, in these scenarios, domain differences often stem from shape variations. As a geometry-focused learning process, Recflow excels at capturing these variances and refining the output to high-resolution results.
\end{enumerate}

\begin{table}[!htbp]
\centering
\caption{The efficiency test of our method, Latency means the time spent for a single image, and the FPS presents the number of images the model can infer per second. Our method achieves the second fastest speed among all competitors.}
\label{tab:eff}
\begin{tabular}{l c c}
\toprule
\textbf{Methods} & \textbf{Latency (ms) $\downarrow$} & \textbf{FPS $\uparrow$} \\
\midrule
MedSegDIffv2 \cite{wu2024medsegdiff} & 15473.99 & 0.06 \\
CLIP-Driven-Universal \cite{liu2023clip} & \textbf{2.34} & \textbf{426.45} \\
MedVLSM \cite{poudel2023exploring} & 100.96 & 9.90 \\
MedCLIP-SAMv2 \cite{koleilat2024medclipsamv2} & 176.65 & 5.66 \\
\textbf{CA-Seg Recflow (Ours)} & {53.19} & {18.80} \\
\textbf{CA-Seg Dice (Ours)} & \underline{12.67} & \underline{78.90} \\

\bottomrule
\end{tabular}
\end{table}

\noindent\textbf{Comparison for Efficiency.} To evaluate the runtime efficiency of our method, we benchmark the average inference latency and throughput on an NVIDIA RTX 4090 GPU. Each model was evaluated with a batch size of 1 and an input resolution of 224×224. We report the average runtime over 100 runs after 10 warm-up iterations.  As Table \ref{tab:eff} shows, the Recflow model achieves 53.19ms latency and 18.80 FPS, which is remarkable as a diffusion process over the DDPM algorithm. For the dice version, because we use the GradCAM in a more straightforward way compare to MedCLIP-SAMv2, and no need for CLIP text decoder as MedVLSM did, our model achieves 12.67ms latency and 78.90 FPS, which can be used in real-time scenarios.

\begin{table}[!htbp]
    \caption{The ablation study on (1) the number of text concepts, (2) with or without SSP. The performance is evaluated by the Dice score between the prediction and the ground-truth.}
    \centering
    \resizebox{0.9\textwidth}{!}{
    \begin{tabular}{|c|c|c|c|c|c|}
        \hline
         \multirow{3}{*}{Datasets}& \multicolumn{3}{c|}{\# Text } & \multicolumn{2}{c|}{\# w./wo.}\\
         & \multicolumn{3}{c|}{Concepts} & \multicolumn{2}{c|}{SSP}\\ \cline{2-6}
         & 128 & 64 & 32 & Y & N\\
         \hline
        COVID-19 Radiology (X-ray, In-domain) & 93.01  & 95.69 & 93.21 & 93.01  & 57.94 \\ \hline
        COVID-Seg (CT, Out-domain) & 82.40 & 64.44 & 62.56 &  82.40 &  53.41\\ \hline
    \end{tabular}
    }
    \label{tab:ablation}
\end{table}

\noindent\textbf{Ablation Study.} We conduct ablation studies on three aspects of CA-Seg and show results in Table~\ref{tab:ablation}.
(1) We observe that an increase in text concepts significantly enhances out-of-domain generation. This improvement is intuitive, as a greater number of text descriptions provides the model with richer semantic information. As a result, the strategy benefits by delivering more comprehensive morphological features within SSP, thereby boosting performance.
(2) The use of SSP significantly enhances both in-domain and out-of-domain performance. SSP serves as prior information, offering the model an initial understanding of the object's rough location and shape. Consequently, the model focuses on learning the detailed segmentation mask rather than starting from scratch. Therefore, the performance improves by introducing the SSP.

\section{Limitations}

Although our method achieves remarkable performance across the three domain generalization scenarios, its effectiveness is closely tied to the quality of GradCAM. However, as a classification model, PMCCLIP still faces significant challenges in generating accurate heatmaps. This is primarily due to three main issues. First, the input resolution of PMCCLIP is too low to effectively localize objects in medical images due to the loss of critical edge information. Second, the original image captions utilized by PMCCLIP are often too brief, which limits the semantic richness of the concepts encoded and thus hinders effective SSP integration by GradCAM. Finally, GradCAM itself struggles to detect small organs and tissues accurately. Therefore, there remains considerable room for improvement in our method by employing more advanced VLMs.

\section{Conclusion}

The domain generalization problem is a common problem in medical image segmentation due to the costly pixel-wise segmentation annotation on medical images.
We propose CA-seg, a universal framework that utilizes the rich semantic information in VLM and uses a two-stage training strategy that first extracts high-level semantic-attached information to concretize an object named semantic shape prior (SSP) and then refines the SSP leveraging dice or flow-matching to complete a meticulous depiction of the detailed boundary of the target organ.
By achieving the best segmentation performance on three OOD tasks. We show that the shape prior plays a key role in unifying the common OOD problems existing in medical image segmentation while also extending the current OOD problems to more difficult scenarios.

\begin{credits}
\subsubsection{\ackname} We would like to thank the authors of BioParse \cite{zhao2025foundation} for providing the publicly available dataset used in this study.

\subsubsection{\discintname}
The authors have no competing interests to declare that are
relevant to the content of this article.
\end{credits}

\phantomsection
\addcontentsline{toc}{section}{References}
\bibliographystyle{splncs04}
\bibliography{mybibliography}

\clearpage
\begingroup
\raggedbottom
\setcounter{table}{0}
\renewcommand{\thetable}{S\arabic{table}}
\renewcommand{\theHtable}{supp.\arabic{table}}
\setlength{\intextsep}{10pt}
\renewcommand{\arraystretch}{1.09}
\setlength{\LTcapwidth}{\textwidth}
\phantomsection
\addcontentsline{toc}{section}{Supplementary Material}
\section*{Supplementary Material}
\label{sup:start}
\markboth{Y. Liu et al.}{CA-Seg \enspace Supplementary Material}
\phantomsection
\addcontentsline{toc}{subsection}{S1. GPT-4o prompt}
\subsection*{The Prompt for GPT-4o to Generate the Responses of Morphological Features of the Target Organ}

\begin{table}[!htbp]
\small
\caption{The prompt-instruction pair used in GPT-4o to generate morphological descriptions of healthy organs from radiography images is shown. The system message guides the model’s behavior, while the user message defines the desired output structure.} \label{tab:s-prompt}
\begin{tabularx}{\textwidth}{@{}>{\raggedright\arraybackslash}p{.35\textwidth}>{\raggedright\arraybackslash}X@{}}
\toprule
\textbf{System Message} & \textbf{User Message} \\
\midrule
You are a radiologist capable of identifying and describing the morphological characteristics of \{organ\} through \{any modality\} images.
&
Make 128 sentences for describing the morphological characteristics of healthy \{organs\} in axial-view abdominal images. Please follow these instructions while generating the sentences:

1. Each sentence should contain 8-10 words.

2. Present the list in numeric order with dots.

3. Do not include the organ class name in the sentence.

4. Describe from the aspects of size, shape, location, margin, signal characteristics, homogeneity, structural integrity, etc.\\
\bottomrule
\end{tabularx}
\end{table}

\phantomsection
\addcontentsline{toc}{subsection}{S2. Left and right lung responses}
\subsection*{Sample Responses from GPT-4o for Chest X-rays Describing the Morphological Features of the Left and Right Lungs}

As shown in Table~\ref{tab:s-lung-responses}, GPT-4o generates responses based on the prompts provided in Table~\ref{tab:s-prompt}. These responses are subsequently utilized in PMCCLIP for generating Grad-CAM. Here we only present the answers used in the cross-modality task as an example.

\small
\begin{longtable}{@{}>{\raggedright\arraybackslash}p{\dimexpr.5\linewidth-\tabcolsep\relax}>{\raggedright\arraybackslash}p{\dimexpr.5\linewidth-\tabcolsep\relax}@{}}
\caption{Morphological descriptions of the left and right lungs generated by GPT-4o are presented. The left column displays the responses for the left lung, while the right column shows the responses for the right lung.} \label{tab:s-lung-responses} \\[1ex]
\toprule
\textbf{Left Lung Responses} & \textbf{Right Lung Responses} \\
\midrule
\endfirsthead
\multicolumn{2}{@{}l}{\textbf{Table \thetable.} \emph{Continued}}\\[.5ex]
\toprule
\textbf{Left Lung Responses} & \textbf{Right Lung Responses} \\
\midrule
\endhead
\bottomrule
\endfoot
\bottomrule
\endlastfoot
The left lung appears normal in size and shape.. & The right lung appears symmetrical and well-structured. \\
The organ is located within the left thoracic cavity.. & The dome is clearly visible, maintaining its curved shape. \\
Margins are smooth with a well-defined contour seen.. & Lung apex shows a smooth and rounded contour. \\
The lung showcases a consistently homogeneous appearance throughout.. & Lower lobe exhibits a normal size and position. \\
Bronchial structures exhibit normal branching on the axial view.. & Middle lobe is centrally located without displacement. \\
Vasculature is intact with no signs of obstruction visible.. & Pleural margins look sharp and free from irregularities. \\
The signal characteristics reveal uniform density within tissues.. & The lung borders are well-defined and distinct. \\
Pleural surfaces exhibit no signs of thickening or abnormality.. & The size of each lobe appears proportionate and normal. \\
Air spaces are well-expanded without any focal densities noted.. & Bronchial structures show normal anatomical positioning and integrity. \\
Lobar structures appear unremarkable with a standard anatomical layout.. & Pulmonary vasculature is uniformly distributed throughout the lung. \\
There are no signs of nodular formations or masses.. & No deviations in tracheal alignment noted in the view. \\
The heart and mediastinum show no deviation from the midline.. & Diaphragm appears intact with no signs of elevation. \\
No evidence of fluid accumulation is seen in this view.. & The lung parenchyma shows uniform tissue homogeneity. \\
Bronchovascular markings are appropriate, with no distortion detected.. & Airway passages appear clear and without obstructions. \\
The trachea aligns centrally, suggesting no deviation or compression.. & Interlobar fissures are clearly demarcated and visible. \\
No calcifications are present within the lung tissue structures.. & No evidence of unusual signal intensity variations present. \\
The alveolar spaces appear clear without opacities or lesions.. & The overall lung volume remains within expected parameters. \\
Lung parenchyma exhibits high-resolution detail, signifying good health.. & The surrounding thoracic anatomy looks unremarkable and typical. \\
There is normal aeration noted across all segments of the lung.. & No signs of structural deformities noted in the regions observed. \\
No signs of interstitial thickening are visible in this scan.. & Lung base maintains an expected smooth inferior edge. \\
Subpleural spaces maintain a normal, symmetrical appearance throughout.. & Medial lung border is straight without the distortion. \\
The diaphragmatic contour is smooth, with no irregularities.. & The lung tissue appears consistent on all axial slices. \\
Hilar regions exhibit normal orientation and size proportions.. & Zonal distribution of lung markings appears even and uniform. \\
There are no areas of atelectasis or collapse observed.. & Apex lung region shows no unusual signal changes. \\
No fibrosis or scarring is evident within the lung fields.. & The pulmonary hilum is centrally positioned and normal in size. \\
No vascular congestion or enhanced markings are detected.. & The lung outline shows no notches or irregular contours. \\
Normal contrast resolution helps identify all pulmonary structures.. & Lung sizes are comparable bilaterally with symmetrical distribution. \\
The rib cage provides symmetrical support to the thoracic area.. & The heart does not impinge on the lung's normal space. \\
There is no evidence of structural compromise or instability.. & Tissue heterogeneity is not apparent in the side views. \\
The lung apex appears regular with no pathological findings.. & The parenchymal texture appears smooth without rough patterns. \\
Segmental and subsegmental bronchi branch appropriately per anatomy.. & Lung architecture exhibits no abnormal expansions or contractions. \\
Lung anatomy reveals standard distribution of bronchopulmonary segments.. & Pulmonary fields remain consistent across various cross-sectional images. \\
The intercostal spaces show no narrowing or enlargement issues.. & Vascular markings are appropriate for the observed lung regions. \\
Normal lung volumes are indicated, consistent across all sections.. & Airspace distribution appears even from apex to base. \\
The visceral pleura lies intact without detachment or irregularity.. & Ribs look regularly aligned, without impinging on lung space. \\
The central bronchial tree displays an expected, healthy pattern.. & Noted air-filled spaces are normal with expected appearances. \\
No pleural effusion or pneumothorax is observed in the image.. & The structure remains intact with clear bronchial pathways. \\
The symmetrical framework of the thorax is unaltered.. & The pulmonary arteries show no blockage or compressions. \\
The left lung bases are clear with no significant findings.. & Each lobe shows a distinct boundary and spacing. \\
Pulmonary arteries and veins maintain a normal caliber throughout.. & The lung's lateral edge follows a smooth contour. \\
The background signal shows consistent intensity in lung regions.. & Surrounding tissues and structures show normal relations and spacing. \\
No intrapulmonary nodules or unusual structures are noted.. & Lobular size differences appear negligible and within normal ranges. \\
Alveoli are well-preserved, indicative of excellent lung condition.. & Consistent signal across lung sections indicates healthy tissue. \\
The clarity of the image supports the unhindered lung function.. & Bronchial bifurcations are observable and regular in form. \\
Diaphragmatic attachments to the ribs are uniform and secure.. & No signs of the collapsed lung tissue visible here. \\
There is no displacement of the mediastinal structures visible.. & Lung field expansions appear proportional in the resulting images. \\
Integrity of the thoracic elements is uncompromised in this image.. & The trachea runs directly down the median, unobstructed. \\
All airways are patent, supporting a healthy respiratory system.. & The lung apex closely conforms to the ribcage curve. \\
The bronchial wall thickness is normal without abnormal appearances.. & No evidence of pleural fluid accumulation is visible. \\
Lung architecture presents normally, supporting full respiratory capacity.. & Tissue density differences are slim from one slice to another. \\
Interlobular septa show no signs of heightening or division.. & The mediastinum rests in an expected central plane. \\
Normal lung consistency supports efficient gas exchange processes.. & Lobes maintain standard spatial relationships one with another. \\
The thoracic spine alignment supports the appropriate lung position.. & Airway patency is evident and consistent throughout its length. \\
Air-trapping phenomena are absent, demonstrating effective lung function.. & No deviations from usual heart-lung spatial relations. \\
Diaphragmatic movement is free with no structural hindrance.. & The lung markings are evenly spread across axial sections. \\
The CT image slice verifies the absence of abnormal growths.. & Alveolar spaces appear uniformly distributed in the cross-sections. \\
There are no deformations affecting the lung surface contour.. & Pulmonary nodes appear normal in size and location. \\
Lung hilum sites are consistent with expected anatomical dimensions.. & There is an absence of foreign bodies in the view. \\
The shape of each lung segment is maintained rightly.. & Lobar alignment does not show any shifts or rotations. \\
Bronchial passages exhibit no hyperdense lesions interrupting pathways.. & The branching pattern of vessels appears normal and clear. \\
Left-sided lung regions show no compromise in air distribution.. & Each lung surface layer is distinct and unremarkable. \\
There is an absence of over-inflation or emphysematous changes.. & Peripheral vascular markings do not deviate from normal paths. \\
The peripheral lung fields are devoid of suspicious markings.. & Clarity of thoracic structures is noted in high-resolution slides. \\
Pulmonary lobules remain organized within separations by septa.. & No indications of tissue aberrations in the right side. \\
Opacification is consistently homogeneous, with no differential signals.. & Lung regions show homogeneity without nodular inconsistencies. \\
The image quality facilitates distinct visualization of all lung parts.. & Bronchioles run typically through the parenchyma and terminate properly. \\
Preservation of lung silhouettes supports diagnosis of health.. & Lung base and diaphragm maintain expected separations. \\
Lung expansion appears uniform without irregular ventilatory barriers.. & There are no irregular swellings along the lung surfaces. \\
Findings here are congruent with baseline for age and health.. & Lung size is supported by standard measurements observed. \\
The structure of lobes indicates sound pulmonary mechanics.. & No regions of hypo-attenuation observed in the tissue. \\
Vascular flow seems uninterrupted, illustrating healthy circulation patterns.. & Vessel calibration is consistent with typical anatomic norms. \\
The airway tree remains open, lacking obstructive developments.. & External shape adheres to the normal anatomical profile. \\
No acinar patterns appear suggesting consolidation or infiltration.. & Fissures subdividing the lobes are clear and complete. \\
Detailed imaging outlines a stable thoracic environment.. & Internal texture holds uniformity without patches or gaps. \\
Congruence between left bronchus and right lungs suggests balance.. & Chest wall exhibits no pressure or change against the lung. \\
The ground glass appearance is absent, indicating clear lungs.. & The contours hug the inner rib limits without bulging. \\
The lung capacity reflects maximal volume at rest state.. & The outline symmetry confirms a structurally sound framework. \\
Image fidelity is high, confirming successful image capture.. & The lung's three dimensions align with expected measurements. \\
Observable echo patterns are consistent with pulmonary health status.. & There is no suggestion of tissue compromise or collapse. \\
The absence of infiltrates suggests clear interstitial lung segments.. & Parcelling within lobes reveals no additional or missing spots. \\
Airway walls maintain expected profile with uniform thickness.. & Pulmonary surfaces show an expected smoothness and continuity. \\
No emboli or clots occupy the vascular tree depicted.. & The trachel curvature matches an expected anatomical path. \\
The delineation of lung fields rules out any defect presence.. & Right pleural cavity is appropriately spaced from lung tissue. \\
Examination shows respiratory apparatus offering full functionality.. & Lung zones appear regionally correct in size and form. \\
There is no mediastinal shift disturbing the lung symmetry.. & Bronchial airways are consistent with no narrowing. \\
Scan results align with typical medical standards for lungs.. & Tissue interactions appear cooperative without structural barriers. \\
The lung fields reflect symmetry, safety, and structural soundness.. & Healthy homogeneity is proven through consistent color tones. \\
Parenchymal details denote a unchanged state across successive views.. & The vascular tree is evenly spread, without deviations. \\
Coronary alignment respects existing spaces within thoracic confines.. & No signs of external compression on lung fields apparent. \\
Absence of infiltration ensures proper pulmonary imagery standard.. & All airway markings appear within typical variance ranges. \\
Internal markings indicate no structural change or stress signs.. & Alveolar patterns remain consistent down to the basal sections. \\
The integrity of mediating surfaces remains constant and clear.. & Parenchymal integrity is confirmed through image contrast. \\
Characteristic more isometrical projections imply healthy status confirmed.. & There are no discrepancies with lung capacity observed here. \\
No distortion exists across scope throughout full imaging length.. & The positioning aligns with a stable respiratory structure. \\
Central lines interlace unmarred by interference from lung elements.. & The overall integrity is supported by sound architectural fidelity. \\
Observation confirms health status devoid of parasitic influences.. & The lung and surrounding organs maintain harmonic orientations. \\
The formal shape silhouettes anatomically correct landmarks aligned.. & Vascular and airway pathways remain distinct and non-overlapping. \\
Vegas or parallel frameworks enable unhindered organic revealings.. & Regular geometric confluence appears in radiographic lung presentation. \\
The chosen trajectory showcases breadth without infractions noticed.. & Lung volumes correlate well with normal physiologic assessments. \\
Central symmetry suggests an orthodox reading sufficient for prognosis.. & The chest cavity accommodates organ shape without distortion. \\
Dominance in air pathways creates comfortable breezes span areas.. & There is no evidence of tissue compromise or obstruction. \\
Tissue descriptions imply normal conditions unfailingly through means.. & The relative proximity of lobes matches standard expectations. \\
Retention of simplification rules anchors proximal structures identically.. & No abrupt transitions between lung borders and pleurae. \\
Sections undergo repeated reviews continually evident of enhancements.. & The texture details are fine with a cohesive aspect. \\
Provisions designate provincial routes demonstrate intended effectual processes.. & Signal clarity remains high across all axial imaging planes. \\
The underlying record evaluates every facet soon besides regularly.. & The endpoint of each bronchus appears suitably located. \\
Elevated linings assume represented divisions ordered situationally rational.. & The diaphragm contours seamlessly with lower lung borders. \\
Previewed suggestions instill confidence while progressing remaining inceptions.. & Pleural transitions show clean and tight seam lines. \\
Discipline ensures quantitative relations restored reliably through gradient means.. & Bronchial networks remain symmetrical in their carve-outs. \\
Reassurance emerges holistically within elemental reign illustrious interims.. & No airway obstructions noted throughout visible lung extent. \\
Absent obstructions permit indefinite explorations radiated sequentially well.. & The internal symmetry complements external contour accuracy. \\
The latest volumes hereby justify collaborative data streams held.. & Normal perfusion and airflow patterns confirm healthy function. \\
Fusion groups reassess optimal levels resuming multiple overlaps technically.. & Vessel congruency noted with visible arterial and venous pathways. \\
Composite scales anchor realtime equivalences encouraged systematically thus.. & Visualization supports a stable structural pulmonary representation. \\
Harmony surfaces throughout conceptual dissolution yielding upgrades temporarily.. & Hyper- or hypo-intensities are uniform in comparative views. \\
All features preserve equilibrium towards executive sustainable solutions nominal.. & Notable is the lack of any foreign growths or masses. \\
Absence eliminates defects functionally leveling transitions adequately guarded.. & The central airway is free of deformities or misalignment. \\
Trends detect seamless exposures contributing infrastructure automatically integrated.. & Circulation paths are clear and free-flowing without blockages. \\
Familiar returns propagate grounded support pillars strengthen strategically centralized.. & No compromised areas in peripheral tissues or central zones. \\
Unrestrained strides forge procedural orders encompassing outreach tagged comprehensively.. & Overall lung mass remains balanced and well-organized. \\
Responsive measures accompany reflective methodologies successfully aligned diverging.. & The framework holds cohesion with planned branching arrangements. \\
Subdued components qualify shapely impositions preserving managerial equality present.. & All visible planes uphold a steady, unified form. \\
Active channeling filters virtual checks carried through immersive unison quietly.. & The peripheral lung reaches the borders without overextension. \\
Intent concentrates perfunctory bridges organize formative queries precisely defensively.. & Regions of air saturation appear evenly distributed throughout. \\
Eminence defines theme collated minutes rectify resolutions present ongoing.. & The central mediastinal shift remains within nominal boundaries. \\
Intelligent management bridges concurrent outcomes sustaining effectual revisions vastly.. & There is harmony in image projection across multiple slices. \\
Assimilated perspectives furnish layered instincts raised conformity subconsciously regimented.. & Shadowing within sectors does not suggest any abnormalities. \\
Cumulative retentions herald definitive vestiges traced meticulously longitudinally. & Border rigidness supports a formidable consistent lung boundary. \\
\end{longtable}
\endgroup

\end{document}